%% file: main.tex
\documentclass[runningheads]{llncs}
\usepackage[T1]{fontenc}
\usepackage{amsmath}
\usepackage{newtxtext}
\usepackage[varvw]{newtxmath}
\usepackage{graphicx,booktabs,array,xurl,float}
\usepackage{xcolor}
\usepackage[hidelinks]{hyperref}
\graphicspath{{figures/}}
\newcommand{\lmax}{\lambda_{\max}}
\newcommand{\code}[1]{\texttt{#1}}
\newcommand{\sq}{\textquotesingle}
\newif\ifhighlight
\highlightfalse                 % changes made in response to the reviews are shown in blue;
\newcommand{\rev}[1]{\ifhighlight{\color{blue}\relax#1}\else#1\fi}
\newenvironment{revblock}{\ifhighlight\color{blue}\fi}{}
\newsavebox{\revfigbox}
\newcommand{\revgraphics}[2][]{\sbox{\revfigbox}{\includegraphics[#1]{#2}}%
  \ifhighlight\usebox{\revfigbox}\llap{{\color{blue}\setlength{\fboxsep}{-\fboxrule}%
  \fbox{\phantom{\usebox{\revfigbox}}}}}\else\usebox{\revfigbox}\fi}
\providecommand{\Description}[1]{}
\input{project-fonts.tex}
\begin{document}
\title{Position-Based Tie-Breaking Distorts Rank-Based Component Selection Even After Recalibration}
\titlerunning{Tie-Breaking Distorts Rank-Based Component Selection}
\author{Albert Nasybullin\textsuperscript{a,*} \and
Artem Tuzov\textsuperscript{b,*} \and
Safina Mukhamedshina\textsuperscript{c} \and
Artem Mikhailin\textsuperscript{d} \and
Dmitrii Vizitei\textsuperscript{e}}
\authorrunning{A. Nasybullin et al.}
\institute{Innopolis University, Innopolis, Russian Federation\\
\textsuperscript{a}\email{levshaazz@gmail.com}; \textsuperscript{b}\email{a.tuzov@innopolis.university}\\
\textsuperscript{c}\email{s.mukhamedshina@innopolis.university}; \textsuperscript{d}\email{a.mikhailin@innopolis.university}\\
\textsuperscript{e}\email{d.vizitei@innopolis.university}\\
\textsuperscript{*}Corresponding authors: Albert Nasybullin and Artem Tuzov}
\maketitle

\begin{abstract}
Double sorting assigns distinct ranks to tied observations. Because features share row
positions, the resulting displacements can create a component in rank-correlation PCA.
We derive an exact decomposition of this distortion and test its consequences for
eigenvalue tests and parallel analysis. On independent binary items, a test at nominal
level 1\% rejected up to 100\% of null samples. Recalibrating each ranking on its own
null restored false-alarm control, but not factor recovery: with mixed-sign binary
factors at 200 rows, parallel analysis selected the true count in at most 1.3\%
of samples, versus 78.5--100\% with average ranks. The decomposition shows how within-tie displacement
can supply a positional component while attenuating real structure. In a public
questionnaire, reversing selected item codings preserved midrank eigenvalues but
changed positional-rank results, an invariance check that needs no true factor count.
Midranks avoid the positional distortion.
\end{abstract}

\begin{figure}[!ht]
\centering
\includegraphics[width=0.86\textwidth]{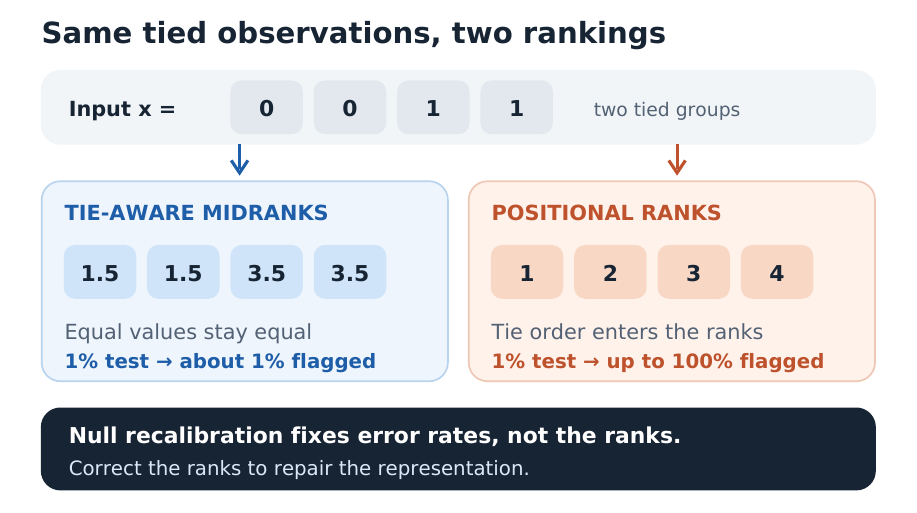}
\Description{The tied values zero, zero, one, one become equal midranks within each pair or four distinct positional ranks. The diagram contrasts the observed rejection rates of a one-percent null test and states that null recalibration cannot repair the ranking.}
\caption{Graphical overview. The rank vectors illustrate tie handling; the rejection rates refer to independent binary null experiments at nominal $\alpha=0.01$, with the positional result showing the worst observed case.}
\label{fig:graphical-overview}
\end{figure}

\section{Introduction}
A double \code{argsort}, \code{np.argsort(np.argsort(x))}, reproduces ranks when all values
are distinct. With ties, it assigns different ranks to equal observations. Because
columns share a row index, those assignments can correlate independent items and
create a leading component. Midranks instead give each tied group its average rank;
they define Spearman correlation on tied data~\cite{kendall1945} and are the default
in SciPy, pandas, and R.

The order left by default \code{argsort} is unspecified within ties and can vary with
the processor, data type, array length, or library version\rev{; stable sorting and ordinal
ranks break ties by row position.} Repeating an analysis on one platform can reproduce the
same wrong answer.

The central question is what happens after the false alarms are fixed. Calibrating the
null for a positional statistic can restore its nominal level, but the ranking still
changes the matrix used to select components. We test that distinction with an
eigenvalue threshold and Horn's parallel analysis~\cite{horn1965}. \rev{No predictive
model is fitted.}

\begin{revblock}
\emph{Relation to established results.} Midranks preserve the Spearman statistic on tied
data~\cite{kendall1945}, and randomized tie-breaking restores an exact permutation null at
a cost in efficiency~\cite{putter1955}; both concern one variable or pair. Our contribution is
multivariate: (i)~a within-tie order shared by all columns makes the displacements
correlated across columns and adds a common component; (ii)~recalibrating the null
restores the error rate but not the matrix, so power and component counts depend on
loading signs; (iii)~an exact decomposition separates attenuation from the added component;
(iv)~item recoding gives a check that needs no known factor count; (v)~cross-machine
differences are traced to NumPy's sort dispatch.

\emph{Three levels of claim.} The \emph{statistical} problem belongs to any rule whose
within-tie order is shared across columns; an exact identity, the eight-row example and
platform-independent ordinal ranks show it. The \emph{implementation} claim is that NumPy's
default \code{argsort} leaves that order to its sort routine, so the idiom inherits the
problem to a degree set by the routine. The \emph{processor} claim is that the routine, and
hence the magnitude, changes with dispatch, array length and data type; its evidence is
observational across machines plus one-host interventions that change dispatch as a whole
(Sect.~\ref{sec:dispatch}).
\end{revblock}

\section{Ranking Rules and a Diagnostic Example}
\label{sec:rules}
We apply four rules to the same observations. \emph{Midranks} give a tied group its average
rank \rev{(SciPy \code{rankdata(method=\sq{}average\sq{})})}.
\emph{Randomized ranks} assign distinct ranks randomly within each tied group, independently
across columns, a classical alternative~\cite{putter1955}; \rev{we add independent
$U(0,10^{-6})$ jitter to the integer levels, which breaks every tie without reordering
distinct levels, and then apply the idiom}. \emph{The idiom} uses two default \code{argsort}
calls\rev{, \code{np.argsort(np.argsort(X,axis=0),axis=0)}, here always on \code{float64}
data (64-bit keys)}. \emph{Ordinal
ranks} assign distinct ranks within ties by row position. The latter are computed by pandas
\code{rank(method=\sq{}first\sq{})}, SciPy \code{rankdata(method=\sq{}ordinal\sq{})}, or a
stable double \code{argsort}\rev{, which agree bit for bit}. All four rules agree without
ties. Random tie-breaking avoids a shared positional component, but attenuates correlations;
it does not compute the usual midrank Spearman statistic.

\rev{\emph{Terminology.} \emph{Tie-breaking ranks} give each column a full permutation of
$1,\ldots,w$ consistent with the order of distinct values: all rules above except midranks.
A rule is \emph{position-based} when its within-tie order is a function of the row positions
shared by all columns: ordinal ranks by definition, the idiom through its sort routine,
whose order is fixed for a given processor path, length and data type but need not be monotone. \emph{Positional ranks} come from a position-based rule; the
\emph{positional component} is the common direction their within-tie displacements add to
the correlation matrix.}

A small example separates the error from genuine dependence. For eight rows, let
$a=(0,0,1,1,0,0,1,1)$ and $b=(0,0,1,1,1,1,0,0)$. Their binary phi coefficient and midrank
correlation are zero. The ordinal-rank vectors are
$r_a=(1,2,5,6,3,4,7,8)$ and $r_b=(1,2,5,6,7,8,3,4)$.
Their correlation is $10/42\approx0.238$. The within-tie displacement is
identical in the two columns and accounts for the entire correlation.

The example is not a finite-sample accident. Each \rev{tie-breaking} rank vector equals
its midranks plus a displacement within tied groups. Their correlation matrix
therefore contains attenuated midrank structure, cross terms, and a displacement
term\rev{, which is common to all columns when the rule is position-based}. We give the exact identity after the component-selection results, where its
terms explain both the false components and the missed mixed-sign factors.

\section{Experimental Design}
\label{sec:design}
The eigenvalue test rejects when the largest eigenvalue of the rank correlation matrix exceeds
a null threshold. The original scans use the Tracy--Widom approximation~\cite{johnstone2001}
with centering and scale
\begin{equation}
\mu=\frac{(\sqrt{\rev{n_{\rm eff}}-1}+\sqrt K)^2}{\rev{n_{\rm eff}}},\qquad
\sigma=\frac{(\sqrt{\rev{n_{\rm eff}}-1}+\sqrt K)(1/\sqrt{\rev{n_{\rm eff}}-1}+1/\sqrt K)^{1/3}}{\rev{n_{\rm eff}}},
\end{equation}
evaluated at \rev{$n_{\rm eff}=w(1+c/K)$ with $c=3.581$}, a calibration from a companion
manuscript in preparation. \rev{Here $c$ is a fixed number carried over from that study; it is
not fitted to any data in this paper.}
The threshold is $\mu+\sigma q_{1-\alpha}$ for the order-one Tracy--Widom quantile. The
implementation is checked against published tables and approximations~\cite{johnstone2001,chiani2014};
the adjacent midrank control checks its realized level on tied data\rev{: 0.0080--0.0117 at
nominal 0.01 over all 16 binary geometries and 0.0097--0.0111 over the category scan
(Sect.~\ref{sec:null})}. \rev{There, $c$ was fitted once by minimizing the mean squared log-ratio of realized to
nominal false-positive rate at $\alpha=0.01$ for rank correlation matrices over a $5\times5$
grid ($K$ from 5 to 30, $w$ from 50 to 1000, 20,000 null samples each), and then frozen.}
The recalibration and parallel-analysis experiments below use their own references and do
not require this constant.

Null samples have independent items uniformly distributed on $L$ categories. The original
scan uses $K=10,w=200$, $L\in\{2,3,4,6,8,16,64\}$, with 20,000 samples per condition;
a binary map covers 16 combinations of $K\in\{5,10,20,40\}$ and
$w\in\{50,100,200,400\}$.
\begin{revblock}
Factor data are generated as $Z_{tj}=\sum_g\lambda_{jg}F_{tg}+(1-h_j^2)^{1/2}e_{tj}$
with independent standard normal $F_{tg}$ and $e_{tj}$ and $h_j^2=\sum_g\lambda_{jg}^2$;
each $Z_{tj}$ becomes the number of cut points $\Phi^{-1}(\ell/L)$, $\ell=1,\ldots,L-1$, lying
below it, which gives $L$ equally likely categories. The power experiments use one factor
with loadings $\lambda_j=s_j\rho^{1/2}$, so items $j$ and $k$ have latent correlation
$s_js_k\rho$. For binary items the midrank correlation equals the phi coefficient, and
dichotomizing at the median turns a latent correlation $r$ into $(2/\pi)\arcsin r$:
0.064 for $\rho=0.10$. Discretization therefore shrinks the observed correlation, most
strongly for binary items; the parallel-analysis runs verify the arcsine value (0.234 at
loading 0.60) before simulating.
\end{revblock}
\rev{Power experiments} vary $K=10$,
$w\in\{200,400\}$, $L\in\{2,5\}$, latent pairwise correlation
$\rho\in\{0,0.01,0.02,0.03,0.05,0.07,0.10,0.15\}$, and loading signs\rev{: all ten
positive, seven positive and three negative, or five of each}.
Each ranking has a 99th-percentile threshold estimated from 20,000 independent null samples,
tested on 20,000 new null samples and 5,000 samples per nonzero $\rho$.
The mixed-sign extension uses $\rho\ge0.02$ and the same thresholds. A separate permutation
test uses 199 permutations and 1,000 samples per point for binary data at $w=200$.

Parallel analysis retains leading observed eigenvalues above their reference quantiles and
stops at the first failure. Horn~\cite{horn1965} compared observed eigenvalues with those of
independent normal data, and Glorfeld~\cite{glorfeld1995} replaced the mean reference
eigenvalue with an upper percentile; our reference \emph{PA-A} follows this route, with
95th percentiles from 2,000 independent normal matrices of matching size. A normal reference
ignores the marginal distributions of the data, which is why Buja and
Eyuboglu~\cite{buja1992} proposed taking the reference from independently permuted columns.
Our reference \emph{PA-B} does so, with 95th percentiles from permuted columns reranked with
the same ranking rule. With 100 permutations and linearly interpolated quantiles,
the attainable PA-B null retention band is $5/101$--$6/101$ when statistic ties are absent,
rather than exactly 5\%; discrete ties can make the rule conservative.
We also check the finite-permutation value
$p=(1+\#\{\lambda_1^{\rm perm}\ge\lambda_1\})/101$.
The simulation grid has $K=12$, zero, one, or two orthogonal factors, loadings of magnitude
$0.40$ or $0.60$ with identical or alternating signs, two or five categories, and 200 or 400
rows: 36 conditions with 400 samples each. In the two-factor model six items load on each
factor\rev{: items 1--6 on the first and 7--12 on the second, each on one factor only, with
every second item of a factor negative under alternating signs}. Additional stored analyses
used squared-multiple-correlation diagonal references and the empirical Kaiser
criterion~\cite{braeken2017}; the main comparison here is PA-A versus PA-B.

\begin{revblock}
\emph{What the error rates mean.} Each eigenvalue has its own 95th-percentile threshold,
and retention stops at the first failure. Without factors, retaining any component is the
event $\lambda_1>q_1$, so null retention estimates this first-step rate (for PA-B,
$5/101$--$6/101$ by exchangeability). With $q$ factors, the reference for $\lambda_{q+1}$
comes from structure-free data, is not conditioned on the retained components, and each
decision depends on the earlier ones; permutation parallel analysis can miss weaker
components next to strong ones~\cite{dobriban2020}. We therefore report empirical accuracy
for the tested designs, not a nominal error rate for the selected count.
\end{revblock}

\rev{All computations ran on CPUs: nine registered runs on AVX-512 and AVX2 x86 paths (including
an AMD EPYC host) and an Apple M1 Pro with a scalar sort, under NumPy 2.0.2, 2.1.3, 2.2.6 and
2.5.2. Interventions set \code{NPY\_DISABLE\_CPU\_FEATURES} before importing NumPy in fresh
processes and measure 11 quantities: positional trend and retained original positions for
fully tied inputs at three lengths, null rejection at lengths 256 and 257, and rejection for
two to four categories at $w=200$, with shared inputs and seeds.}

Rankings are paired on the same samples. For binary rejection or accuracy differences we use
McNemar comparisons; mean-eigenvalue differences use paired standard errors, and directional
component-count changes use a sign test. Reported rate intervals are 95\% Wilson intervals.
At level 0.01 with 20,000 samples the Monte Carlo standard error is approximately 0.0007;
with 400 samples a proportion has standard error at most 0.025.

The recalibration, later parallel-analysis/WSS experiments, and AVX-512 intervention had
local design documents committed before their runs; the original null scans and first
intervention did not. A mixed-sign pilot prompted one pipeline check without changing its
hypotheses. The category-boundary and attenuation explanations followed the original null and
real-data results; alignment predictions were tested on new loading signs after the first
recalibration run\rev{, and the closed-form approximation came from a later audit}. Unsuccessful
predictions remain in the analysis record.

\section{Position-Based Ranking Creates Components Under Independence}
\label{sec:null}
The idiom rejected all independent binary samples in 9 of the 16 window geometries at nominal
$\alpha=0.01$; the midrank control ranged from 0.00795 to 0.01170. At $K=40,w=200$ the
mean idiom eigenvalue was 9.53 against a threshold of 2.15, while midranks gave 1.97.
Table~\ref{tab:levels} shows that the documented, deterministic ordinal rule is still worse
with several categories. Determinism therefore supplies reproducibility without correcting
the statistic.

\begin{table}[!tb]
\caption{Null rejection rates at nominal 0.01: $K=10,w=200$, 20,000 samples per cell.
The x86 idiom column is the AVX-512 run. Midrank, randomized, and ordinal rejection counts
agree across recorded x86 and ARM level scans.}
\label{tab:levels}
\centering\small
\begin{tabular}{rrrrrr}
\toprule
$L$ & Idiom, x86 & Idiom, ARM & Midranks & Randomized & Ordinal\\
\midrule
2 & 1.00000 & 0.64525 & 0.01005 & 0.00975 & 1.00000\\
3 & 0.50630 & 0.03385 & 0.01055 & 0.01055 & 0.99995\\
4 & 0.09495 & 0.01480 & 0.00970 & 0.01070 & 0.83845\\
6 & 0.01225 & 0.01120 & 0.01110 & 0.01110 & 0.09855\\
8 & 0.01050 & 0.01105 & 0.00990 & 0.01020 & 0.02430\\
\bottomrule
\end{tabular}
\end{table}

\section{Recalibration Restores the Level but Changes Power}
\label{sec:power}
A platform- and design-specific null reference can control Type I error even for the
distorted statistic. A column-permutation test also controls its finite-sample level under
independence, because the observed and permuted samples are exchangeable and the statistic
is fixed~\cite{hope1968,jockel1986}. Neither changes the underlying statistic or removes
attenuation. Our simulation-calibrated references held the nominal rate in all 32 checks
(largest $|z|=1.63$). The separate 199-permutation test rejected 13 idiom and 11 midrank
samples of 1,000 under the null.

\begin{figure}[!tbp]
\centering
\revgraphics[width=\textwidth]{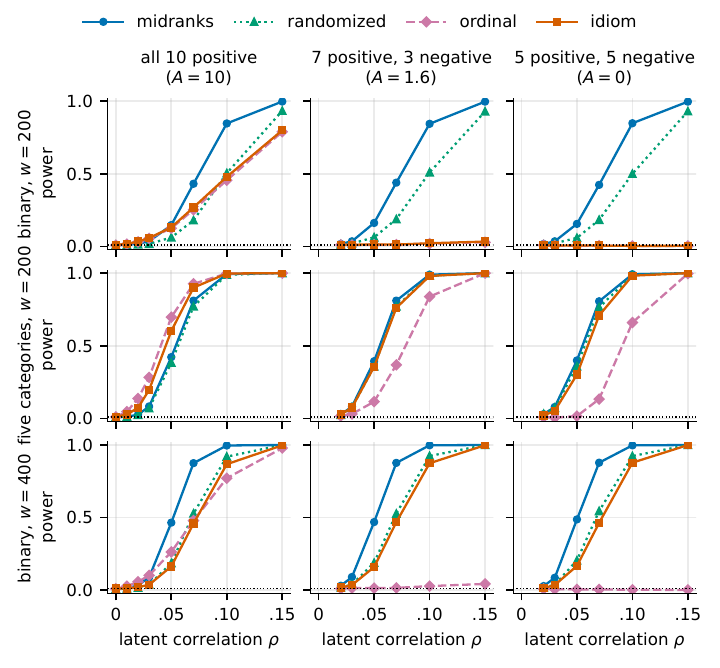}
\Description{Nine panels compare recalibrated power by loading signs, category count,
and sample size. The idiom nearly never detects mixed-sign binary factors at 200 rows.}
\caption{Null recalibration leaves loading-dependent power gains and losses.
Power after recalibrating each rule on its own null, $K=10,\alpha=0.01$,
AVX2 host; 5,000 samples per nonzero point and 20,000 at zero. Columns \rev{have all ten
loadings positive ($A=10$), seven positive and three negative ($A=1.6$), and five of each
($A=0$), where $A=K^{-1}(\sum_js_j)^2$}. Rows have binary items at
200 rows, five-category items at 200 rows, and binary items at 400 rows.\rev{ The dotted
line marks the nominal level.}}
\label{fig:power}
\end{figure}

Power depended on the direction of real structure (Fig.~\ref{fig:power}). \rev{We summarize
the sign pattern by the alignment $A=K^{-1}(\sum_js_j)^2$: 10, 1.6 and 0 for the three
patterns; Sect.~\ref{sec:mechanism} derives its role.} With all ten
loadings positive and binary items at $w=200$, the recalibrated idiom gained power for
weak factors: 5.8\% versus 3.5\% at latent correlation $\rho=0.03$. Above the crossing
near $\rho=0.04$, it lost: 47.9\% versus 84.7\% at $\rho=0.10$. The idiom statistic
responded immediately along the positional direction, whereas the midrank eigenvalue
began responding after the factor separated from noise. The loss at stronger correlations
was not a smaller mean shift: the shift was 0.43 versus 0.29 at $\rho=0.10$, but its null
standard deviation was 0.187 versus 0.059. With five categories at $w=200$ it was more
powerful throughout the measured range, including 60\% versus 42\% at $\rho=0.05$.

With five positive and five negative loadings, binary items at $w=200$, and
$\rho=0.02$--$0.15$, the idiom rejected only 0.4--0.8\% of samples while midrank power
rose from 1.7\% to 99.7\%. With seven positive and three negative loadings, the idiom rejected
1.1--3.3\%. The idiom's leading eigenvector remained aligned with the positional
direction (median $(\sum_jv_j)^2\approx9.8$ of 10). Balanced signs lowered its mean
statistic by 0.010--0.063, close to the 0.010--0.072 range predicted by the
alignment approximation derived below.
With five categories the informative-range losses were 4--10 percentage points.
At $w=400$ the AVX2 idiom lost about 41 points at $\rho=0.07$ for all three sign
patterns. Randomized ranks also lost power through attenuation, reaching 50\% versus
85\% for binary items at $w=200,\rho=0.10$. After recalibration, the test controls false
alarms for the specified null, but its sensitivity depends on how factor loadings align with
the positional direction.

\section{Parallel Analysis and Component Selection}
\label{sec:pa}
For binary null samples with $K=12,w=200$, the idiom and ordinal ranks retained at least
one component in all 400 samples against the normal reference; midranks did so in 5.0\%.
At $w=400$ the idiom retained one to six components in 52.8\% of null samples, consistent
with a scrambled positional component spread across directions. Ordinal ranks also
failed with five categories: spurious-retention rates were 60.5\% at 200 rows and 96.3\%
at 400 rows. The permutation reference returned all variants to 4.5--6.8\% retention.

\begin{figure}[!tbp]
\centering
\revgraphics[width=\textwidth]{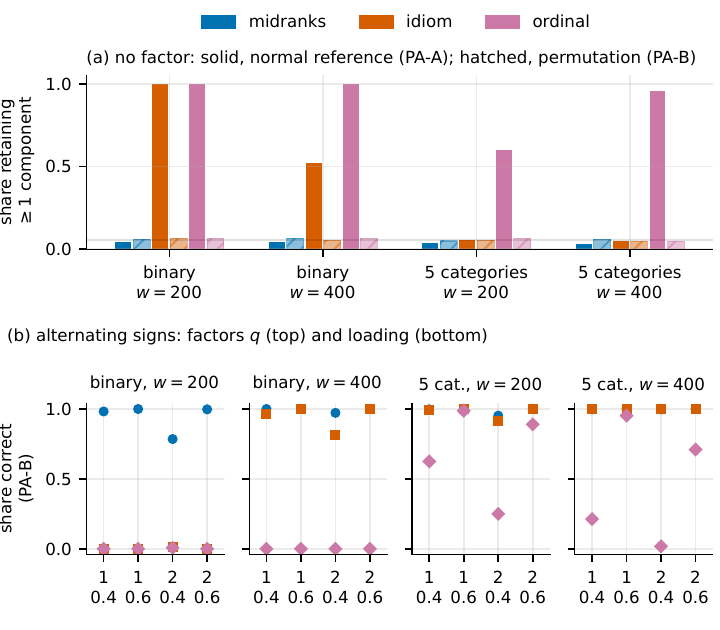}
\Description{Panel a compares null component retention under normal and permutation references.
Panel b compares component-count accuracy for alternating-sign factors across binary
and five-category items and sample sizes of 200 and 400.}
\caption{The permutation reference controls null retention but can miss mixed-sign binary
factors. Parallel analysis, $K=12$, 400 samples per condition, AVX2 hosts.
(a) Retaining a component under the null: PA-A normal reference versus PA-B same-rule
permutation reference; the band is $5/101$--$6/101$.
(b) PA-B component-count accuracy by category count and sample size, with one or two
alternating-sign factors and loading magnitude 0.40 or 0.60.}
\label{fig:pa}
\end{figure}

Correct null calibration did not guarantee successful factor recovery. With alternating
signs and binary items at $w=200$, PA-B recovered the true number of factors in 0--1.3\%
of idiom samples versus 78.5--100\% with midranks; ordinal ranks gave 0--0.8\%
(Fig.~\ref{fig:pa}). The leading positional eigenvalue is present in both the observed
and permuted matrices. It can fall below its recalibrated reference, causing the sequential
rule to stop before reaching real factors at subsequent eigenvalues. This account is
supported by the stored spectra and was identified after the experiment. \rev{It resembles
the known tendency of permutation parallel analysis to miss weaker components next to
strong ones~\cite{dobriban2020}, but here the blocking eigenvalue is created by the ranking
itself and appears in both the observed and the reference spectra.} Against the normal
reference the idiom instead reported one extra factor in 97.5--100\% of one-factor
mixed-sign binary samples. With five equally likely categories the idiom's PA-B accuracy
stayed within 0.04 of midranks in every measured condition; the effect is not uniformly
large on all discrete features. With same-sign loadings, factor and positional directions
overlap, so one-factor recovery was often correct; a weaker second factor was lost
(PA-B accuracy 0.32 versus 0.80).

\begin{revblock}
\emph{Robustness extension.} After review we added unequal category probabilities,
loadings 0.3--0.7, factor correlations $\psi\in\{0.3,0.5\}$, $K\in\{6,24\}$ and
$w\in\{100,1000\}$: 81 cells of 400 samples, designed and committed before the run
(Table~\ref{tab:r40}); two repeated original cells reproduced the stored results exactly.
PA-B kept null retention at 4--8\% for every rule. PA-A retained a spurious component in every
binary null sample for both positional rules at $w\le256$, and skewed five-level items raised
the idiom's rate from 6\% to 46\%, as $t\approx\sum_c\pi_c^2$ (Sect.~\ref{sec:mechanism})
predicts. With binary alternating-sign factors both positional rules were correct in at most
3\% of samples, against 94--100\% for midranks (62\% at $\psi=0.5$). Skewed binary items
also cost them same-sign factors: the idiom was correct in 65\% and 44\% of samples against
99\% and 97\% for midranks ($q=2$, loading 0.6). At $w=1000$ the AVX2 partition scrambles the
within-tie order: the idiom was correct in 99--100\% but kept 92\% PA-A null retention, and
ordinal ranks were never correct. With five equally likely categories the idiom stayed at
99--100\% in every size condition, whereas ordinal ranks fell to 38\% and 12\% ($q=1,2$) at
$K=24$.
\end{revblock}

\input{r40_table}

\section{Exact Decomposition of the Distortion}
\label{sec:mechanism}
\rev{In words: the rank correlation matrix has three parts: midrank correlations, shrunk
because ties carry less variance; cross terms, which average to zero; and correlations among
within-tie displacements. A position-based rule gives every column a similar displacement,
so the last part adds a common factor while the first shrinks real structure.
Appendix~\ref{app:derivations} gives each step.}

The eight-row example generalizes to an exact identity. For $w$ rows and $K$ columns,
a \rev{tie-breaking ranking} can be written $r_j=m_j+d_j$,
where $m_j$ denotes midranks and $d_j$ the displacement
within ties. Set
\begin{equation}
V=\frac{w^2-1}{12},\qquad
T_j=\frac{1}{12w}\sum_g(n_{jg}^3-n_{jg}),
\end{equation}
where $n_{jg}$ is the size of tied group $g$ in column $j$. \rev{Let $M$ be the $w\times K$
matrix of centered midranks $m_j-(w+1)/2$, let $\Delta$ have columns $d_j$, and for
$w\times K$ matrices with centered columns define $G(A,B)=A^\top B/(wV)$.} The correlation
matrix of the \rev{tie-breaking} ranks splits exactly as
\begin{equation}
\label{eq:split}
R=\underbrace{G(\rev{M},\rev{M})}_{S}
 +\underbrace{G(\rev{M},\rev{\Delta})+G(\rev{\Delta},\rev{M})}_{\rev{Q}}
 +\underbrace{G(\rev{\Delta},\rev{\Delta})}_{P}.
\end{equation}
To verify the identity, each tied group has displacements summing to zero, so centered
midranks are orthogonal to their own displacements. Every full permutation has squared norm
$wV$, whereas $\|m_j-\bar m_j\|^2=w(V-T_j)$. Expanding the rank inner products gives
Eq.~\eqref{eq:split} and
\begin{equation}
\label{eq:attenuation}
S_{jk}=\rev{C^{\rm mid}_{jk}}
 \sqrt{(1-T_j/V)(1-T_k/V)},\quad
S_{jj}=1-T_j/V,\quad \rev{Q}_{jj}=0,\quad P_{jj}=T_j/V,
\end{equation}
\rev{where $C^{\rm mid}$ is the midrank (Spearman) correlation matrix.}
Thus $P$ is positive semidefinite, but its \emph{off-diagonal} contribution on a chosen
direction can have either sign. Under a row-exchangeable sample, $\rev{Q}$ has mean zero.
Randomized displacements are independent across columns and give mean-zero off-diagonal
entries in $P$; \rev{position-based} rules can give correlated displacements. The exact
identity does not require a stable sort or a monotone positional trend.

The tie share satisfies $T_j/V\approx\sum_c\pi_{jc}^3$, with category proportions
$\pi_{jc}$: about $0.25$ for balanced binary items and $0.04$ for five equally likely
categories. Balanced binary correlations in $S$ are therefore approximately three quarters
of their midrank values. Under independent items, $S+\operatorname{diag}(P)$ is close to the
identity; the off-diagonal part of $P$ can supply a spurious factor.

The decomposition explains when the positional component becomes visible to spectral
inference. Let $t_j$ be the correlation of the ranks of column $j$ with the row index. For ordinal ranks
on $L$ equally likely categories, $t_j\approx1/L$\rev{; more generally
$t_j\approx\sum_c\pi_{jc}^2$, when categories are independent of row order}. If the
displacement carries a common trend $t$, the off-diagonal entries of $P$ are approximately
$t^2$ and yield a population eigenvalue $1+(K-1)t^2$. The spiked-model separation
condition~\cite{baik2005} gives the approximate category boundary
\begin{equation}
\label{eq:bbp}
(K-1)t^2>\sqrt{K/w},\qquad
L^*=\left(\frac{K-1}{\sqrt{K/w}}\right)^{1/2}.
\end{equation}
This is an idealized explanation, not an exact finite-sample law for tied correlation
matrices\rev{: it treats a fixed row trend as a random spike over an identity bulk
(Appendix~\ref{app:derivations} lists the assumptions)}. At $K=10,w=200$ it gives $L^*=6.3$
without fitting. The measured idiom trend is
$0.85$ of the ordinal trend on binary items and $0.37$--$0.53$ with three to eight categories.

With strong real dependence, attenuation removes a fraction of the midrank signal while the
positional component supplies an additional amount. For equal tie shares, projection on the
leading unit midrank eigenvector $v$ gives the exact bookkeeping identity
\begin{equation}
\label{eq:deficit}
\lambda_{\rm mid}-\lmax(R)
=\frac{T}{V}(\lambda_{\rm mid}-1)-v^\top \rev{Q}v
-\left(v^\top Pv-\frac{T}{V}\right)-\gamma,
\end{equation}
where \rev{$\lambda_{\rm mid}$ is the largest eigenvalue of $C^{\rm mid}$ and}
$\gamma=\lmax(R)-v^\top Rv\ge0$ is the Rayleigh gap. With unequal tie shares the
attenuation term is instead $\lambda_{\rm mid}-v^\top Sv-\sum_jv_j^2T_j/V$\rev{; in both
cases the third term is the off-diagonal part of $P$ on $v$}.

For a weak factor with loading signs $s_j\in\{-1,1\}$ and midrank correlation magnitude
$\rev{\kappa}$, the first-order response along a dominant all-ones positional direction is
\begin{equation}
\label{eq:alignment}
\Delta\lmax\approx(1-T/V)(A-1)\rev{\kappa},
\qquad A=K^{-1}\Bigl(\sum_js_j\Bigr)^2.
\end{equation}
The alignment $A$ is $K$ for identical signs and $0$ for balanced signs. A balanced-sign
factor can lower the statistic that the upper-tail test uses to detect dependence. The
population approximation holds only while the positional component supplies the leading
direction.

\section{Two Real Questionnaires}
\label{sec:real}
Real questionnaires do not supply a known true factor count. Item recoding still
gives a checkable requirement: reversing selected items changes signs of midrank
correlations but preserves their eigenvalues. For a diagonal sign matrix $D$, the
recoded matrix must satisfy $C'=DCD$. We use this invariant before interpreting
component counts.

The IPIP Big Five data from the Open-Source Psychometrics Project have 50 five-point items
and 19,718 complete response sets~\cite{big5,goldberg1992}\rev{: the data set lists 19,719
records, and we drop the one record in which all 50 answers are missing (coded 0), keeping
rows whose 50 answers all lie in 1--5}. We use the first 20 items for
the eigenvalue test and all 50 for parallel analysis, as recorded without reverse-keying.
The Wisconsin Schizotypy Scales--Short Forms (WSS-SF) \rev{were analyzed by Christensen
et al.~\cite{christensen2018}; we use the data files they deposited on OSF under
CC0~\cite{christensen2018osf}. The files} comprise 60 binary items in
four scales, with 5,831 respondents and an independent sample of 2,171. Their published coding is keyed; we also
reverse 18 identified reverse-keyed columns back to their raw coding. The mapping was
inferred from item labels and the published item list rather than supplied explicitly
in the data file. Endorsement rates are 3.6--33.5\%.

Each coding uses the same resampled respondents and permutations.
The eigenvalue tests use 2,000 independently column-permuted bootstrap samples at each
size; Big Five dependent eigenvalues also use 2,000 samples of 200 rows. Parallel analysis
uses 500 samples at each size and 300 in the independent WSS sample. WSS PA-B uses 50
permutations, giving attainable retention $3/51$--$4/51$ absent statistic ties; other PA-B
analyses use 100. Samples with constant WSS items are redrawn and counted in the artifacts.

On the Big Five permutation null, ordinal ranks rejected 98.5\% of samples, the idiom
4.25\% on x86, and midranks 1.05\%. The idiom rate on ARM was 1.65\%; with 2,000
samples its interval overlaps the midrank interval. The implementation can thus
inflate null rejection on these items, though the ARM contrast is unresolved.

Dependent Big Five data initially told the opposite story: the mean leading eigenvalue
fell from 6.280 with midranks to 6.015 with the x86 idiom. A lower value suggested
that the positional contribution might be negative under mixed signs. The exact
split showed it was positive ($+0.011$). Attenuation of the midrank signal dominated
instead (net 0.282); the small cross term and Rayleigh gap complete the observed
0.266 deficit up to rounding. The same ranking error can therefore create a null
component and weaken a real one.

For Big Five parallel analysis with 200 rows, PA-A midranks retained five components in
257 of 500 samples and six in 236. The idiom retained more components in 273 paired
samples and fewer in 6, shifting the average from 5.50 to 6.04. PA-B showed a similar
shift. With 400 rows, PA-A counts disagreed in 15\% of samples, in both directions.
There is no known true count here, so we report differences, not a proved false sixth
component.

\begin{figure}[!tbp]
\centering
\revgraphics[width=\textwidth]{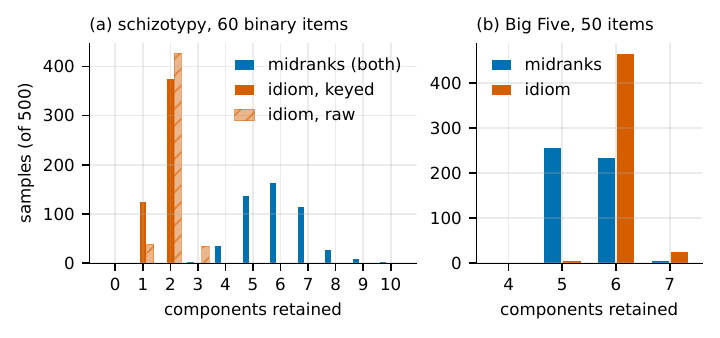}
\Description{Histograms compare retained components under midranks and the idiom.
WSS changes from about six to about two, with a difference across item codings;
Big Five shifts from five or six toward six.}
\caption{PA-A on real questionnaires, 500 samples of 200 respondents, AVX2 hosts.
(a) WSS-SF: midrank counts are invariant to item recoding, while idiom counts depend
on coding and are much lower. (b) Big Five: the idiom shifts the count toward six.}
\label{fig:real}
\end{figure}

WSS makes the coding check decisive. Midrank eigenvalues were identical under keyed
and raw coding, as $C'=DCD$ requires. The idiom's PA-A count changed between codings
in 31.8\% of paired 200-row samples and 34.3\% in the independent respondent sample;
at 400 rows the respective rates rose to 51\% and 52\%. Its selected dimension thus
depends on arbitrary item coding even though the true factor count is unknown.

The same data show how large the distortion can be. On 200-row samples, midranks
retained 5.98 PA-A components on average, while the idiom retained 1.75 under keyed
coding and 1.99 under raw coding (Fig.~\ref{fig:real}). The idiom and ordinal ranks
rejected every permutation-null sample at both tested sizes and in both codings;
midrank rejection stayed near 1\%. A same-rule permutation reference removed those
null alarms but did not restore the component counts: PA-B idiom means were 3.12
and 3.09 at 200 rows, and 0.65 and 1.49 at 400 rows. Skewed items have a median
tie share of 0.71, magnifying both attenuation and positional displacement.

\section{Processor Dispatch Changes the Magnitude of the Error}
\label{sec:dispatch}
The representation failures above arise from how ties are ranked. We next examine why
the same code produces different magnitudes of distortion across processors \rev{(the third
level of claim in Sect.~1). In plain terms, NumPy's default \code{argsort} hands the array to
different sorting routines depending on processor, array length and data type; each leaves
ties in a different order, so the same line yields a strong, weak or scrambled positional
trend.}
The vendored \code{x86-simd-sort} implementation contains the branch
\code{if (right + 1 - left <= 256)}.
It appears in \code{src/xss-common-argsort.h} at the inspected submodule commit
\code{9a1b616d}~\cite{x86simdsort}. Small partitions use bitonic
sorting networks; larger ones first undergo a vectorized partition. The branch is on
\emph{partition} length, so a long input later encounters the networks again on smaller
partitions. This \rev{is consistent with} behavior above 256 \rev{being} mixed rather than a uniform second rule.
For 32- and 64-bit keys the path differs between AVX-512 and AVX2. The tested ARM host,
and 8- or 16-bit keys on the tested x86 hosts, use a scalar sort.

On x86, the positional trend of an alternating binary input changed from 0.369 at 256
elements to between $-0.015$ and $-0.012$ at 257. The corresponding rejection rate changed
from 1.0000 to 0.13545 or 0.23110. ARM had no jump: 0.7388 versus 0.73910.
Registry values repeat to their last stored digit within a path: two AVX-512 machines gave
0.13545, four AVX2 runs gave 0.23110, and three runs on the same ARM machine gave 0.73910.
One early AVX2 label is inferred from outputs because processor flags were not yet recorded;
the ARM repeats establish determinism on one host rather than replication across ARM hosts.

Cross-machine comparisons are observational. The new AVX-512 intervention supplies the
causal comparison on one host: disabling AVX-512 reproduced the three quantities separating
its path from AVX2, leaving eight unchanged; disabling AVX2 as well reproduced all 11 scalar
quantities (Table~\ref{tab:intervention}). An earlier AVX2-host intervention also reproduced
all 11 scalar quantities. The variable changes NumPy's dispatch as a whole, so the causal
claim is about dispatch; attribution within it to sorting rests on the deterministic probes\rev{,
and we do not claim to isolate individual sorting mechanisms. The evidence shows that
dispatch changes the magnitude of the distortion; it does not single out which step inside
a dispatched sort produces each value}.
The data-type intervention corroborates it: 8- and 16-bit inputs gave scalar rejection rates
0.736--0.737 on both x86 hosts. The constant and path are version-specific and may change;
NumPy warns that unstable sorting results can change between releases~\cite{numpy2notes}.

\begin{table}[!tb]
\caption{One-host intervention, Intel Xeon at 2.00 GHz, NumPy 2.1.3.
Counts are out of 20,000 binary samples, $K=10,w=257,\alpha=0.01$.
Each row reproduces the corresponding recorded path on the three distinguishing quantities.}
\label{tab:intervention}
\centering\small
\begin{tabular}{lrrr}
\toprule
Configuration & Rejections & Trend, $w=257$ & Trend, $w=400$\\
\midrule
As installed & 2,709 & $-0.01181$ & $-0.01589$\\
AVX-512 disabled & 4,622 & $-0.01461$ & $-0.00375$\\
AVX-512 and AVX2 disabled & 14,782 & $-0.17051$ & $-0.17850$\\
\bottomrule
\end{tabular}
\end{table}

\section{Practical Implications and Limitations}
Use average ranks for Spearman correlations of tied features. For a complete, finite
matrix \code{X} with observations in rows and nonconstant features in columns:
\begin{verbatim}
from scipy.stats import rankdata
import numpy as np
ranks = rankdata(X, axis=0, method='average')
C = np.corrcoef(ranks, rowvar=False)
\end{verbatim}
In pandas, use \code{DataFrame.rank()} with its default average method, or use a library
Spearman correlation. Apply the same documented policy for missing values and constant
features in all comparisons. Stable double sorting and deterministic ordinal ranks do
not fix the positional error. Table~\ref{tab:checks} gives three checks of a custom pipeline.

\begin{table}[!tb]
\caption{Checks for rank preprocessing and spectral component selection. Compare spectra,
not only selected counts; equality is up to numerical rounding.}
\label{tab:checks}
\centering\small
\begin{tabular}{p{0.25\textwidth}p{0.69\textwidth}}
\toprule
Check & Expected behavior and scope\\
\midrule
Permute columns independently & With the intended null reference, the test should attain
its stated false-alarm rate. Rerank after permutation; calibration is checked separately
from representation correctness.\\
Reverse selected item codings & For an order-reversing recoding, correct midrank matrices
satisfy $C'=DCD$ and have identical eigenvalues. This tests invariance without a known
true factor count.\\
Reorder rows jointly & A common permutation of observations leaves the midrank correlation
matrix and its eigenvalues unchanged. Preserve the same observations and missing-value policy.\\
\bottomrule
\end{tabular}
\end{table}

These checks concern the rank preprocessing rule, and average ranks do not solve all issues
in PCA or factor analysis of discrete data. Skewed binary correlations can yield difficulty
factors even with correct ranks. For this reason, parallel analysis of categorical items often
uses polychoric or tetrachoric correlations~\cite{olsson1979}, and its accuracy has been
studied for ordered polytomous items and for unequal category proportions~\cite{timmerman2011,lubbe2019}.
Because these correlations are estimated from contingency tables, they avoid the ranking
mechanism studied here. Major
libraries' defaults already use average ranks; the risk examined here lies in custom
code and documented ordinal options used for a different statistical purpose. A public-code
search on 17 August 2026 matched 10,176 Python files containing
\code{np.argsort(np.argsort(}, 3,408 containing \code{.argsort().argsort()}, and
2,756 containing \code{rank(method=\sq{}first\sq{})}. These overlapping counts
measure code patterns, not affected analyses.

\rev{The power simulations cover 10 items with equally likely categories, equal loadings and
one factor. The extended parallel-analysis simulations add unequal category probabilities,
loadings from 0.3 to 0.7, factor correlations up to 0.5, 6--24 items and 100--1000 rows, but
not mixed item types or more than two factors.} The original
null map covers 5--40 items and 50--400 rows; the real questionnaires broaden the
distributions but supply no ground-truth factor count. We did not run these analyses
on full samples of thousands of respondents, ordered rows related to responses, ARM
server processors, or GPU sorts. The sorting partition bound and NumPy's dispatch behavior can change.
The observational registry cannot isolate every cross-machine difference, and the
controlled switch changes all processor-specific NumPy routines; the sorting probes
provide the narrower attribution. Random jitter produced one exact float64 tie in 2,000 Big Five
samples; its cross-platform mean eigenvalue difference was about $6\times10^{-8}$.
The exact decomposition clarifies why the same ranking code can generate false null
components and suppress real mixed-sign factors. Recalibration is useful for error
control, but it does not turn a \rev{statistic computed from positional ranks} into the intended midrank
statistic. For component selection on tied features, a correct preprocessing rule and
invariance checks address the failure at its source.

\subsubsection{Data, Code, and Generative AI Use.}
The supplemental source package provides analysis code, reproduction notebooks,
versioned experimental designs, summary evidence with a source map and SHA-256 hashes,
and the retained full run records for the revision experiments, including raw spectra
and executed cloud notebooks. These frozen records support the reported numerical
claims; they are not an archive of every pilot or attempted run. Reproducing
processor-specific results requires the documented NumPy version and dispatch path.
A permanent public archive has not yet been established. Questionnaire data are obtained
from their cited public sources. This work is a secondary analysis of anonymized public
data and collects no new participant data.

The work used extensive assistance from Claude (Anthropic, several model versions,
August--September 2026) through a coding agent. Under author direction it wrote and
revised analysis and simulation code, executed cloud computations, drafted experimental
designs, analyzed stored outputs, searched literature and software sources, and drafted
and revised manuscript text, tables, and figures. Separate instances reviewed designs
and audited outputs; these instances of the same model family were not independent
human reviewers. Codex (OpenAI, October 2026) audited the existing material and prepared
this shorter conference version, revised its presentation around representation construction
and component selection, and prepared its formatting and supplemental package without
running new scientific experiments. The authors are responsible for the scientific content,
interpretation, source verification, and final manuscript.

\begin{revblock}
\emph{Human verification.} The authors independently re-derived Eqs.~(3)--(7) following Appendix~A and verified
the reported numerical results against the stored evidence and source data, including
the Big Five record count. They supplemented and corrected the analyses and derivations
and revised and proofread the manuscript in full.
\end{revblock}

\subsubsection{Disclosure of Interests.}
The authors declare that they have no competing interests.

\ifhighlight % references corrected or added in the revision are shown in blue
\makeatletter
\let\rev@bibitem\bibitem
\renewcommand{\bibitem}[1]{\normalcolor\rev@bibitem{#1}\@ifundefined{revbib@#1}{}{\color{blue}}}
\@for\rev@k:=baik2005,chiani2014,johnstone2001,kendall1945,putter1955,christensen2018osf,%
dobriban2020,x86simdsort\do{\expandafter\gdef\csname revbib@\rev@k\endcsname{}}
\makeatother
\fi
\bibliographystyle{splncs04}
\bibliography{refs}

\appendix
\renewcommand{\theHsection}{appendix.\Alph{section}}
\begin{revblock}
\section{Derivations of Eqs.~(3)--(7)}
\label{app:derivations}
\emph{Eqs.~(3)--(4), exact.} A tied group $g$ of size $n=n_{jg}$ in column $j$ occupies
rank positions $a_g+1,\ldots,a_g+n$; a tie-breaking rule assigns them to the group's rows in
some order, while every row gets the midrank $a_g+(n+1)/2$. So the group's displacements
are a permutation of $k-(n+1)/2$, $k=1,\ldots,n$: they sum to zero and
$\|d_j\|^2=\sum_gn_{jg}(n_{jg}^2-1)/12=wT_j$. Ranks and midranks share the mean $(w+1)/2$,
and $M_{\cdot j}$ is constant within each group, so $M_{\cdot j}^\top d_j=0$. Every centered
full permutation has squared norm $wV$, hence $R_{jk}=(M_{\cdot j}+d_j)^\top(M_{\cdot k}+d_k)/(wV)$,
which expands to Eq.~(3); $\|M_{\cdot j}\|^2=w(V-T_j)$ then gives Eq.~(4), and $P$ is a Gram
matrix. With exchangeable rows, the column-$j$ values within a column-$k$ tied group are
exchangeable under the rule's order, so $E[Q]=0$. With proportions $\pi_{jc}$,
$T_j/V=\sum_c(n_{jc}^3-n_{jc})/\{w(w^2-1)\}=\sum_c\pi_{jc}^3+O(w^{-1})$.

\emph{Eq.~(5), approximate.} Assume ordinal ranks, categories independent of row position,
and large $w$. A row at position $i$ in category $c$ has about $n_{jc}i/w$ earlier members,
so $d_{ij}\approx n_{jc}(i/w-1/2)$ and, averaging over $c$,
$E[d_{ij}]\approx t_j(i-\tfrac{w+1}{2})$ with $t_j=\sum_c\pi_{jc}^2$ ($=1/L$ for equal
categories). This $t_j$ is also the rank--index correlation, and $P_{jk}\approx t_jt_k$
($j\ne k$) because the centered index has squared norm $wV$. Under independent items
$S+\operatorname{diag}P\approx I$, so with common $t$ the population matrix is about
$(1-t^2)I+t^2\mathbf 1\mathbf 1^\top$, with top eigenvalue $\ell=1+(K-1)t^2$. For i.i.d.\
rows with one spike $\ell$ over a unit bulk, the sample top eigenvalue separates when
$\ell-1>\sqrt{K/w}$~\cite{baik2005}; $t=1/L$ gives Eq.~(5). The step is heuristic: the
positional component is a fixed row trend rather than a random factor, the entries are
discrete, and the bulk is $1-t^2$. For the idiom, $t$ is its measured trend.

\emph{Eq.~(6), exact.} With $v$ the top eigenvector of $C^{\rm mid}$,
$\lmax(R)=v^\top(S+Q+P)v+\gamma$; equal tie shares give $v^\top Sv=(1-T/V)\lambda_{\rm mid}$,
and adding and subtracting $T/V$ gives Eq.~(6). As $P_{jj}=T_j/V$, the third term is
$v^\top(P-\operatorname{diag}P)v$.

\emph{Eq.~(7), first order.} The positional matrix $R_0\approx(1-t^2)I+t^2\mathbf 1\mathbf 1^\top$
has top eigenvector $u=\mathbf 1/\sqrt K$ separated by $Kt^2$. A weak factor with
$C^{\rm mid}_{jk}=s_js_k\kappa$ ($j\ne k$) adds $(1-T/V)s_js_k\kappa$ off the diagonal of $S$;
we assume it leaves $P$ unchanged and neglect $Q$ (mean zero). Then
$\Delta\lmax\approx u^\top\Delta S\,u=(1-T/V)\kappa\{(\sum_js_j)^2-K\}/K$, which is Eq.~(7),
valid while $(1-T/V)K\kappa$ is small relative to $Kt^2$.
\end{revblock}
\end{document}

%% file: project-fonts.tex
\ifdefined\pdfmapfile
  \pdfmapfile{+newtx.map}
  \pdfmapfile{+txfonts.map}
  \pdfmapfile{+qtm.map}
\fi

%% file: r40_table.tex
\begin{table}[!tb]
\ifhighlight\color{blue}\fi
\caption{Post-review robustness extension: percent of 400 samples, midranks/idiom/ordinal.
Null: at least one component retained without factors. Correct: PA-B count equals the number $q$
of alternating-sign factors (loading 0.6 unless stated; $\psi$, factor correlation). --: not in
the design. AVX2 sort path, NumPy 2.1.3; idiom values at $w>256$ are kernel-specific.}
\label{tab:r40}
\centering
\setlength{\tabcolsep}{4pt}
\begin{tabular}{@{}lllll@{}}
\toprule
Condition & Null, PA-A & Null, PA-B & Correct, $q=1$ & Correct, $q=2$ \\
\midrule
\multicolumn{5}{@{}l}{\emph{Category probabilities} ($K=12$, $w=200$)}\\
\quad binary, 20\% ones & 4/100/100 & 5/5/5 & 98/0/0 & 99/1/0 \\
\quad binary, 5--35\% ones by item & 5/100/100 & 5/7/7 & 97/0/0 & 98/2/2 \\
\quad five levels, skewed & 4/46/100 & 5/7/7 & 100/99/14 & 100/93/2 \\
\multicolumn{5}{@{}l}{\emph{Loadings, factor correlation} (binary, $K=12$, $w=200$)}\\
\quad loadings 0.3--0.7 & -- & -- & 100/0/0 & 100/0/0 \\
\quad loadings 0.3--0.7, $\psi=0.3$ & -- & -- & -- & 94/0/0 \\
\quad loadings 0.6, $\psi=0.3$ & -- & -- & -- & 100/0/0 \\
\quad loadings 0.3--0.7, $\psi=0.5$ & -- & -- & -- & 62/2/0 \\
\multicolumn{5}{@{}l}{\emph{Items and rows} (binary)}\\
\quad $K=6$, $w=200$ & 5/100/100 & 6/6/6 & 100/0/0 & 99/0/0 \\
\quad $K=24$, $w=200$ & 6/100/100 & 6/6/6 & 100/0/0 & 100/0/0 \\
\quad $K=12$, $w=100$ & 7/100/100 & 8/8/7 & 100/0/0 & 99/0/0 \\
\quad $K=12$, $w=1000$ & 4/92/100 & 5/4/7 & 100/100/0 & 100/99/0 \\
\bottomrule
\end{tabular}
\end{table}